%% file: main.tex
\documentclass[10pt,twocolumn,letterpaper]{article}

\usepackage[pagenumbers]{cvpr} 
\input{preamble}

\definecolor{cvprblue}{rgb}{0.21,0.49,0.74}
\usepackage[pagebackref,breaklinks,colorlinks,allcolors=cvprblue]{hyperref}

\def\confName{CVPR}
\def\confYear{2027} 

\title{\texorpdfstring{R\textsuperscript{3}}{R3}: Region-Relation Reasoning for All-in-One Image Restoration}

\author{%
  \resizebox{\dimexpr\textwidth-2\tabcolsep\relax}{!}{%
    Jiazhe Wei\textsuperscript{1},
    Kangbiao Shi\textsuperscript{1}\thanks{Corresponding author.}\kern0.12em,
    Pengwei Zhang\textsuperscript{2},
    Wei Dong\textsuperscript{3},
    Haofei Qian\textsuperscript{1},
    Peng Wu\textsuperscript{1},
    Axi Niu\textsuperscript{1}
  }\\
  \textsuperscript{1}Northwestern Polytechnical University\\
  \textsuperscript{2}Institute of Automation, Chinese Academy of Sciences\\
  \textsuperscript{3}Xi'an University of Architecture and Technology
}

\begin{document}
\setcounter{footnote}{1}
\maketitle
\input{sec/0_abstract}

\input{sec/1_intro}
\input{sec/2_related}
\input{sec/3_methodology}
\input{sec/4_experiment}
\input{sec/5_Conclusion}

{
    \small
    \bibliographystyle{ieeenat_fullname}
    \bibliography{main}
}

\pdfobjcompresslevel=0
\pdfcompresslevel=9
\end{document}

%% file: preamble.tex
\usepackage{pifont}
\usepackage{booktabs}
\usepackage{multirow}
\usepackage{graphicx}
\usepackage[table]{xcolor}
\usepackage{colortbl}

\definecolor{cddL}{RGB}{204,121,0}   
\definecolor{cddH}{RGB}{110,110,125} 
\definecolor{cddR}{RGB}{0,128,140}   
\definecolor{cddS}{RGB}{128,72,170}  

\usepackage{array,amsmath,amssymb,algorithm,algpseudocode}
\graphicspath{{figures/}}

\PassOptionsToPackage{hypertexnames=false}{hyperref}
\usepackage{graphicx}

%% file: sec/0_abstract.tex
\begin{abstract}
All-in-One Image Restoration (AiOIR) aims to handle heterogeneous degradations with a unified model, yet representing degradation conditions remains challenging. Existing methods have evolved from global to pixel-wise and region-wise conditioning, but still treat regions independently, overlooking the relations among different regions. To address this, we propose \textbf{R\textsuperscript{3}} (\textbf{R}egion-\textbf{R}elation \textbf{R}easoning), which enables severely degraded regions to leverage complementary information from less degraded, semantically corresponding regions within the same image. We first employ a Region Formation Module (RFM) to merge spatially adjacent candidate regions with similar semantic features into coherent restoration units. Second, we introduce an MLLM-based Relation Reasoning Prompter (RRP) to compare these units, rank their relative degradation severity, and identify candidate content correspondences. We construct severity-order edges from the resulting rankings and filter candidate correspondences based on semantic consistency, severity direction, and local structural compatibility to establish content-correspondence edges. These edges form a region relation graph. Finally, we develop a graph-guided diffusion bridge network to exploit inter-region relations for spatially adaptive restoration. Extensive experiments demonstrate that R\textsuperscript{3} achieves state-of-the-art performance on six restoration tasks and composite-degradation benchmarks.
\end{abstract}

%% file: sec/1_intro.tex
\section{Introduction}
\label{sec:intro}

Image restoration is a fundamental task in low-level vision that aims to recover clean images from degraded observations. Existing restoration methods typically require the degradation type to be known in advance and train a dedicated network for each specific degradation~\citep{Fu2017DDN,Ren2019PReNet,He2011DCP,Cai2016DehazeNet,Zhang2017DnCNN,Zhang2018FFDNet,Nah2017DeepDeblur,Cho2021MIMOUNet, HVICID, DWCNet}, making them ill-suited to real-world scenes where multiple unknown degradations may be coupled. All-in-One Image Restoration (AiOIR) has thus emerged to handle multiple unknown degradations within a single model. Since degradation types are unknown at inference, the model must identify degradation information from the input itself and convey it to the restoration process, making the representation of degradation conditions a central problem in AiOIR.

\begin{figure}[t]
  \centering
  \includegraphics[width=\linewidth]{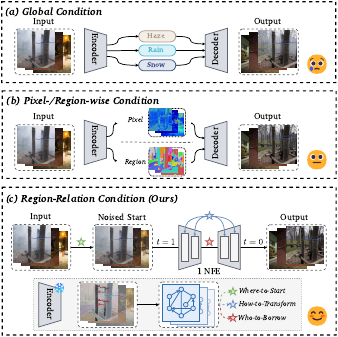}
  \caption{\textbf{Comparison of AiOIR methods.} (a) Global condition shared across the whole image; (b) pixel-/region-wise conditions that treat each unit independently; (c) our region-relation condition, which explicitly models the relations among regions.}
  \label{fig:teaser}
\end{figure}

However, representing degradation conditions is challenging because real-world degradations exhibit \textbf{spatial heterogeneity}: different regions of the same image often differ in both degradation type and severity, particularly when multiple degradations co-occur. Early AiOIR methods adopt a \textit{global condition} shared across all spatial positions~\citep{Li2022AirNet,Valanarasu2022TransWeather,Potlapalli2023PromptIR,Luo2024DACLIP,Conde2024InstructIR,Guo2024OneRestore} (Fig.~\ref{fig:teaser}(a)), imposing identical guidance on regions with different degradation types and severities. To address this heterogeneity, existing methods explore spatial adaptivity through \textit{pixel-wise conditions}~\citep{Tu2026UDBM,Kim2026UCMNet,Yin2026QUSR}, yet do not organize spatial locations into semantically coherent units. In parallel, recent methods adopt \textit{region-wise conditions}~\citep{Zhang2026ClearAIR,Li2026SSR,He2026FIT} (Fig.~\ref{fig:teaser}(b)), but still treat each region as an independent unit, conditioning it only on its own features. Nevertheless, exploiting complementary information across regions requires identifying which regions need more restoration and which can serve as reliable references based on their relative degradation severity and content correspondence. For instance, when a tree trunk is obscured by dense haze, a clearer, structurally corresponding segment of the same trunk elsewhere in the image may provide complementary texture evidence unavailable from the degraded region itself.

To this end, we propose \textbf{R\textsuperscript{3}} (\textbf{R}egion-\textbf{R}elation \textbf{R}easoning), which enables severely degraded regions to leverage complementary information from less degraded, semantically corresponding regions within the same image and reformulates spatially heterogeneous restoration as intra-image evidence routing among restoration units (Fig.~\ref{fig:teaser}(c)). We represent the degraded image as a region relation graph $\mathcal{G}$, where restoration units serve as nodes and two types of edges encode their relations: \textit{severity-order edges} and \textit{content-correspondence edges}.

In the \textit{Perception Stage}, we first employ a \textit{Region Formation Module (RFM)} to group spatially adjacent candidate regions with similar semantic features into semantically coherent restoration units. We then introduce an \textit{MLLM-based Relation Reasoning Prompter (RRP)} to compare these units, rank their relative degradation severity, and identify candidate content correspondences. The resulting rankings define the severity-order edges. Meanwhile, \textit{Triple Correspondence Verification (TCV)} filters candidate correspondences based on semantic consistency, severity direction, and local structural gating. Only candidates passing all three checks are retained as content-correspondence edges. Together, these two types of edges form the region relation graph.

In the \textit{Restoration Stage}, diffusion bridges are well suited to image restoration because they transport degraded observations toward clean images rather than generating from pure noise~\citep{Liu2023I2SB,Zhou2024DDBM}. However, existing bridges rely on globally shared or pixel-wise schedules to guide this transport~\citep{Tu2026UDBM,Wang2026RDBM}. In contrast, our graph guides region-wise transport through three interfaces: \textit{Where-to-Start}, \textit{How-to-Transform}, and \textit{Who-to-Borrow}. \textit{Where-to-Start} determines each region's transport starting point according to its relative degradation severity, giving more severely degraded regions greater generative freedom. \textit{How-to-Transform} modulates each region's transformation based on its attributes and inter-region relations. \textit{Who-to-Borrow} exploits TCV-verified content-correspondence edges to identify less degraded reference units, enabling target regions to draw on their complementary information.

Our main contributions can be summarized as follows:

\noindent\ding{113} We propose \textbf{R\textsuperscript{3}}, to the best of our knowledge, the first AiOIR framework to explicitly model inter-region relations, thereby formulating spatially heterogeneous restoration as evidence routing among restoration units.

\noindent\ding{113} R\textbf{\textsuperscript{3}} constructs a region relation graph $\mathcal{G}$ for each image, comprising severity-order edges and TCV-verified content-correspondence edges. The graph guides a diffusion bridge by determining transport starting points (\textit{Where-to-Start}), modulating restoration features (\textit{How-to-Transform}), and selecting texture references (\textit{Who-to-Borrow}).

\noindent\ding{113} Extensive experiments on multi-degradation, composite-degradation, and real-world benchmarks show that R\textsuperscript{3} achieves state-of-the-art performance.

%% file: sec/2_related.tex
\section{Related Work}
\label{sec:relatedwork}

\subsection{All-in-One Image Restoration}
Image restoration has long been studied mainly under single-degradation settings, whereas AiOIR guides a shared network with degradation conditions to handle multiple degradations. Early AiOIR methods adopt a global condition, extracting a degradation representation from the whole image through contrastive learning~\citep{Li2022AirNet}, learnable weather queries~\citep{Valanarasu2022TransWeather}, input-dependent prompts~\citep{Potlapalli2023PromptIR}, or vision-language cues~\citep{Luo2024DACLIP,Conde2024InstructIR,Guo2024OneRestore}. However, being shared by the entire image, such conditions struggle to characterize degradations that are heterogeneously distributed in space.

\begin{figure*}[t]
  \centering
  \includegraphics[width=\textwidth]{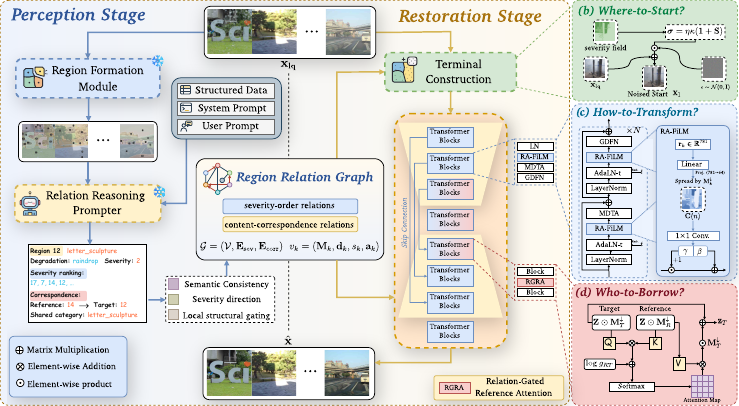}
  \caption{\textbf{Overview of R\textsuperscript{3}}. The Perception Stage constructs severity-order edges from RRP-predicted rankings and content-correspondence edges from TCV-verified candidates. The resulting graph guides a single-step diffusion bridge through \textit{Where-to-Start}, \textit{How-to-Transform}, and \textit{Who-to-Borrow}.}
  \label{fig:overview}
\end{figure*}

To capture this heterogeneity, pixel-wise conditions estimate a spatial map for the image, an idea with a long history in single-task restoration~\citep{He2011DCP,Cai2016DehazeNet,Li2017AODNet,Zhang2018DIDMDN,Yang2017JORDER,Wei2018RetinexNet,Zhang2018FFDNet}. Uncertainty maps further remove the reliance on physical models~\citep{Yasarla2019Uncertainty} and have recently been extended to AiOIR~\citep{Tu2026UDBM,Kim2026UCMNet,Yin2026QUSR}. Nevertheless, pixel-wise conditions are estimated independently at each location, and individual pixels lack a stable semantic identity.

To endow conditions with semantics, region-wise conditions align them with segmentation regions~\citep{Zhang2026ClearAIR}, superpixels~\citep{Li2026SSR}, or degradation-adaptive tokens~\citep{He2026FIT}. However, these methods still treat each region as an independent unit, leaving severely degraded regions unable to draw on evidence from other regions.

Related forms of cross-region information reuse have also been explored in image restoration. Image patches recur within and across scales~\citep{Glasner2009SRSingle,Zontak2011InternalStatistics}, enabling non-local methods~\citep{Buades2005NLM,Dabov2007BM3D,Mei2020CSNLN} to aggregate similar patches, but without distinguishing which is better preserved. Haze-lines~\citep{Berman2016NonLocalDehaze} introduce directionality by anchoring hazier pixels to the clearest pixel of the same color, yet rely on a dehazing-specific prior. Reference-based super-resolution~\citep{Zhang2019SRNTT,Yang2020TTSR,Jiang2021C2Matching,Cao2022DATSR} explicitly transfers texture from external clean images. In contrast, R\textsuperscript{3} exploits intra-image evidence through verified, severity-ordered correspondences.

\subsection{Diffusion Bridges for Image Restoration}
Unlike conditional diffusion models that start sampling from Gaussian noise~\citep{Saharia2023SR3,Wang2024StableSR,Lin2024DiffBIR}, diffusion bridges construct a transport path between two known endpoint distributions~\citep{Liu2023I2SB,Yue2023ResShift,Zhou2024DDBM}, starting from the degraded observation itself, thus exploiting the structural information it retains and avoiding multi-step sampling from noise. Building on this, recent methods further modulate the transport with pixel-wise residuals or uncertainty, achieving spatially adaptive single-step restoration~\citep{Wang2026RDBM,Tu2026UDBM,Yin2026QUSR}. However, these pixel-level signals lack semantic organization.
R\textsuperscript{3} instead regulates transport with a region-level severity field that preserves semantic identity and is derived from joint intra-image comparison.

%% file: sec/3_methodology.tex
\section{Methodology}
\label{sec:method}

As shown in Fig.~\ref{fig:overview}, R\textsuperscript{3} comprises two stages. The \textit{Perception Stage} forms restoration units and constructs a region relation graph with severity-order and verified content-correspondence edges (Secs.~\ref{sec:overview}--\ref{sec:graph}). The \textit{Restoration Stage} uses this graph to guide a single-step diffusion bridge through \textit{Where-to-Start}, \textit{How-to-Transform}, and \textit{Who-to-Borrow} (Sec.~\ref{sec:inject}), with the relational conditions incorporated through progressive training (Sec.~\ref{sec:train}).

\subsection{Region Relation Graph}
\label{sec:overview}

\textbf{Restoration units.} A restoration unit is a semantically coherent image region that
serves as a node for routing restoration evidence. Its semantic
identity allows it to be referenced and compared with other units.
We represent the degraded image as $K$ restoration units with soft
masks $\{\mathbf{M}_k\}_{k=1}^{K}$ that sum to $1$ at each pixel. Each unit
is assigned degradation attributes during relation
proposal.

\textbf{Region relation graph.} The region relation graph consists of a node set $\mathcal{V}$, severity-order edges $\mathbf{E}_\text{sev}$, and content-correspondence edges $\mathbf{E}_\text{corr}$:
\begin{equation}
  \mathcal{G} = (\mathcal{V}, \mathbf{E}_\text{sev}, \mathbf{E}_\text{corr}),\quad
  v_k = (\mathbf{M}_k, \mathbf{d}_k, s_k, \mathbf{a}_k).
  \label{eq:graph}
\end{equation}
Each node $v_k$ corresponds to a restoration unit and records its soft mask $\mathbf{M}_k$, degradation categories $\mathbf{d}_k$, severity level $s_k \in [0,1]$, and semantic feature $\mathbf{a}_k$. The severity-order edges $\mathbf{E}_\text{sev}$ encode the relative order of degradation among units, thereby characterizing their relative restoration demands. A directed edge $R \to T$ in $E_{\mathrm{corr}}$ designates
$R$ as an eligible reference unit for transferring texture evidence
to target unit $T$. Each edge carries a structural gate
weight $g_{RT} \in (0,1]$, computed by TCV as described in
Sec.~\ref{sec:graph}.

\subsection{Graph Construction}
\label{sec:graph}

As illustrated in Fig.~\ref{fig:overview}, we construct the region relation graph through a \textit{coarse-to-fine}, \textit{propose-and-verify} pipeline. RFM first forms semantically coherent restoration units. RRP then predicts their attributes, ranks them by degradation severity, and proposes candidate content correspondences. The severity ranking defines the severity-order edges, while TCV progressively filters candidate correspondences through semantic consistency, severity direction, and local structural gating to establish reliable content-correspondence edges.

\begin{figure}[t]
\centering
\includegraphics[width=\linewidth]{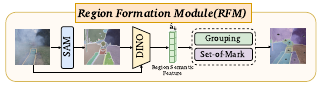}
\caption{\textbf{Region Formation Module (RFM) Architecture.} }
\label{fig:rfm}
\end{figure}

\textbf{Region formation.} Regular grid patches~\cite{ViT} may span multiple objects or split a single object across patches. We use a \textit{Region Formation Module (RFM)} to form restoration units from image content, as shown
in Fig.~\ref{fig:rfm}. SAM-HQ~\cite{sam_hq} first generates candidate
masks, and dense DINOv3 features~\cite{simeoni2025dinov3} provide a semantic
descriptor for each candidate. We then apply \textit{Semantic
Grouping} to merge spatially adjacent candidates with similar
descriptors into restoration units with soft masks $\mathbf{M}_k$. For each
unit $k$, we compute its semantic feature $\mathbf{a}_k$ by
averaging the final-layer dense DINOv3 features with weights given
by $\mathbf{M}_k$.

\begin{figure*}[t]
  \centering
  \includegraphics[width=\textwidth]{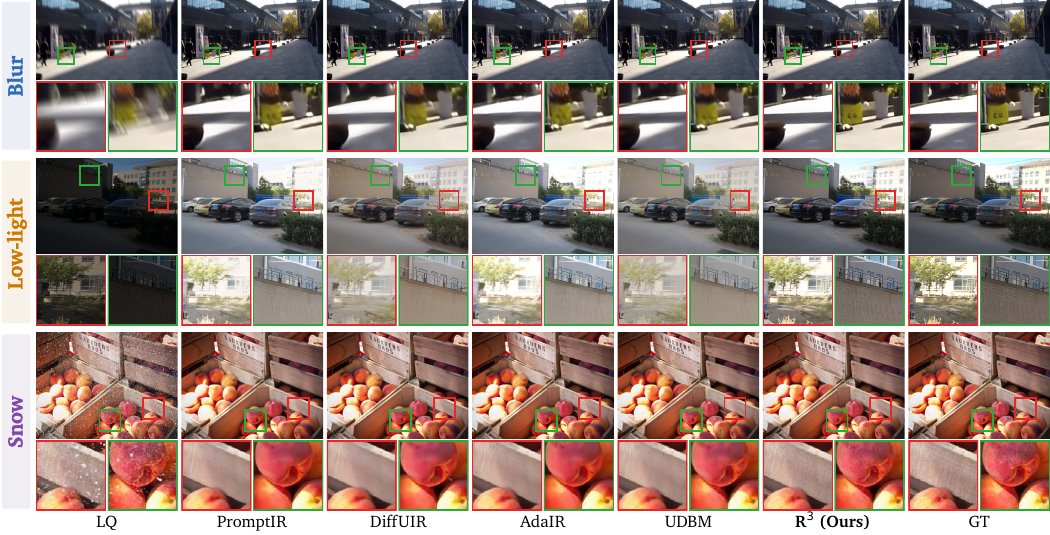}
  \caption{\textbf{Qualitative comparison on deblurring, low-light enhancement, and desnowing.} Zoom in for details.}
  \label{fig:qual_six}
\end{figure*}

\textbf{Relation proposal.} When a region is examined in isolation, its degradation level is often difficult to determine, and the levels of different degradation types are difficult to place on a common absolute scale. Moreover, mining correspondences requires open-vocabulary semantic recognition and the exclusion of non-borrowable content such as faces and text. MLLMs combine visual understanding with open-vocabulary semantics and can jointly compare multiple units within the same input, which meets these requirements. Accordingly, we design a \textit{Relation Reasoning Prompter (RRP)}. Following the Set-of-Mark prompting paradigm~\citep{yang2023setofmark}, we overlay the contours and indices of the restoration units on the image. Taking both the degraded image and the image overlaid with indices as input, RRP outputs a structured result
\begin{equation}
  \mathcal{A} = \big(\{c_k, \mathbf{d}_k, \tilde{s}_k\}_{k=1}^{K}, \pi, \mathcal{I}, \hat{\mathbf{E}}_\text{corr}\big),
  \label{eq:rrp}
\end{equation}
where $c_k$ is the open-vocabulary semantic category, $\tilde{s}_k$ the severity level, $\pi$ the ranking of all units by severity, from which $\mathbf{E}_\text{sev}$ is derived, $\mathcal{I}$ the set of non-borrowable units, and $\hat{\mathbf{E}}_\text{corr}$ the candidate content correspondences. Since all units are compared within the same input, the severity levels are calibrated by the range of degradation actually present in the image, which sidesteps absolute calibration across degradation types and across images.

\textbf{Triple Correspondence Verification (TCV).}
A shared semantic category alone does not establish that a reference
unit contains texture suitable for transfer to a target unit. TCV
therefore screens each candidate content-correspondence edge
$R \to T$ in three successive stages.
(i) \textit{Semantic consistency.} We retain the edge only if the RRP
predicts the same semantic category for $R$ and $T$ and neither unit
belongs to $\mathcal{I}$.
(ii) \textit{Severity direction.} We retain the edge only if $s_R < s_T$,
so that the estimated degradation severity is lower in the reference
unit than in the target unit.
(iii) \textit{Local structural gating.} For each edge that passes the
first two stages, we evaluate local correspondence at the patch level.
Let $\mathcal{P}_T$ denote the set of patches in $T$. For each
$p \in \mathcal{P}_T$, we compute the maximum cosine similarity
$m_p^R$ between its DINOv3 feature and the DINOv3 features of patches
in $R$. We compute $m_p^{\mathrm{null}}$ in the same way using
patches from unrelated units. The structural gate weight is
\begin{equation}
  g_{RT} = \mathrm{clip}\Big(
    \operatorname*{med}_{p \in \mathcal{P}_T} m_p^R
    -
    \operatorname*{med}_{p \in \mathcal{P}_T} m_p^{\mathrm{null}},
    \,0,\,1
  \Big).
  \label{eq:gate}
\end{equation}
We add an edge that passes the first two stages to
$\mathbf{E}_\text{corr}$ only if $g_{RT} > 0$, which requires the
median best-match similarity to $R$ to exceed the median for unrelated units.

\subsection{Graph-Guided Diffusion Bridge}
\label{sec:inject}

Inspired by previous work~\citep{Wang2026RDBM,Tu2026UDBM,Yin2026QUSR}, we construct a single-step diffusion bridge with a region-relaxed terminal, and the restoration network $f_\theta$ follows a U-Net~\citep{Olaf2015UNet} architecture. The region relation graph is injected into the network hierarchically: \textit{Where-to-Start} acts on the starting point of the bridge and the network input, \textit{How-to-Transform} modulates every Transformer block, and \textit{Who-to-Borrow} acts on the two lowest resolution levels.

\textbf{\textit{Where-to-Start.}} This interface determines the starting point of each unit on the transport path. Mildly degraded units require only slight correction, whereas severely degraded units require substantial erasure and reconstruction, so a starting point shared by the whole image cannot satisfy both. We therefore synthesize a severity field $\mathbf{S}(n) = \sum_{k} s_k\, \mathbf{M}_k(n)$ from the soft masks and severity levels in the graph, where $n$ denotes a pixel location, and let the path time and the noise intensity vary with $\mathbf{S}$. Given a global time $t \in [0,1]$, the local time at location $n$ is defined as
\begin{equation}
  \boldsymbol{\tau}_t(n) = \max\!\left(0,\ 1 - \frac{1-t}{\rho_{\min} + (1-\rho_{\min})\,\mathbf{S}(n)}\right),
  \label{eq:localtime}
\end{equation}
\ie, a unit with severity level $s$ is transported only within the terminal segment of the path of length $\rho_{\min} + (1-\rho_{\min})\,s$. The corresponding intermediate state is
\begin{equation}
  \mathbf{x}_t = (\mathbf{1}-\boldsymbol{\tau}_t)\odot\mathbf{x}_{\text{hq}} + \boldsymbol{\tau}_t\odot\mathbf{x}_{\text{lq}} + \boldsymbol{\sigma}_t\odot\boldsymbol{\epsilon},
  \label{eq:xt}
\end{equation}
where $\boldsymbol{\epsilon}\sim\mathcal{N}(\mathbf{0},\mathbf{I})$, and the noise amplitude $\boldsymbol{\sigma}_t$ first increases and then decreases with $\boldsymbol{\tau}_t$ and is scaled by $(\mathbf{1}+\mathbf{S})$. At $t=1$, we obtain the region-relaxed terminal
\begin{equation}
  \mathbf{x}_1 = \mathbf{x}_{\text{lq}} + \eta\,\kappa\,(\mathbf{1}+\mathbf{S})\odot\boldsymbol{\epsilon},
  \label{eq:terminal}
\end{equation}
where $\kappa$ and $\eta$ control the overall noise scale and the terminal noise level, respectively. The restoration network predicts the clean endpoint in residual form, $\hat{\mathbf{x}}_0 = \mathbf{x}_{\text{lq}} - f_\theta(\mathbf{x}_t, \mathbf{x}_{\text{lq}}, t, \mathcal{G})$, and inference takes a single step at $t=1$. Consequently, severely degraded units start farther from the observation and have wider terminal distributions, thereby gaining more generative freedom. Since the soft masks transition smoothly across unit boundaries, the starting point also remains continuous at the junctions between adjacent units.

\textbf{\textit{How-to-Transform.}} This interface determines how each unit is transformed in the network. Which units a given unit is more degraded than, and from which units it can borrow texture, cannot be read directly from the pixels. We therefore construct a relational feature for each node:
\begin{equation}
  \mathbf{r}_k = \big[\, \underbrace{s_k, o_k, \mathbf{d}_k, \omega_k, \bar{\mathbf{a}}_k}_{\text{unit attributes}},\ \underbrace{g^{\text{in}}_k, g^{\text{out}}_k, \bar{\mathbf{a}}_{j^*(k)}}_{\text{relational state}} \,\big],
  \label{eq:relfeat}
\end{equation}
where $o_k$ is the normalized rank derived from $\mathbf{E}_\text{sev}$, $\omega_k$ the area ratio, $\bar{\mathbf{a}}_k$ the normalized semantic feature, $g^{\text{in}}_k = \sum_j g_{jk}$ and $g^{\text{out}}_k = \sum_j g_{kj}$ the weighted in-degree and out-degree, and $\bar{\mathbf{a}}_{j^*(k)}$ the semantic feature of the best reference unit $j^*(k)$, \ie, the reference unit with the largest gating value, which is set to a zero vector if the unit has no reference. The relational features are expanded along the soft masks into a spatial conditioning map $\mathbf{C}(n) = \sum_{k} \mathbf{M}_k^{\downarrow}(n)\, \mathbf{r}_k$, where $\mathbf{M}_k^{\downarrow}$ is the soft mask downsampled to the current scale. Region-Adaptive FiLM (RA-FiLM) then generates pixel-wise scales and shifts from the conditioning map to modulate the normalized features of every Transformer block. The output layer of RA-FiLM is zero-initialized.

\definecolor{rbestred}{RGB}{145,15,28}
\definecolor{rbestbg}{RGB}{255,227,227}
\definecolor{rsecondblue}{RGB}{0,78,185}
\definecolor{rsecondbg}{RGB}{227,244,255}
\definecolor{rthirdgreen}{RGB}{0,120,50}
\definecolor{rthirdbg}{RGB}{232,250,233}
\newcommand{\rbest}[1]{\rhighlight{rbestbg}{rbestred}{#1}}
\newcommand{\rsecond}[1]{\rhighlight{rsecondbg}{rsecondblue}{#1}}
\newcommand{\rthird}[1]{\rhighlight{rthirdbg}{rthirdgreen}{#1}}
\newlength{\rhighlightwidth}
\setlength{\rhighlightwidth}{1.12cm}
\newcommand{\rhighlight}[3]{%
  \begingroup\setlength{\fboxsep}{0pt}%
  \smash{\colorbox{#1}{\makebox[\rhighlightwidth][c]{\rule[-0.5ex]{0pt}{2.1ex}\textcolor{#2}{\bfseries #3}}}}%
  \endgroup}
\newcommand{\rpanelgap}{\par\vspace{0.6mm}}
\newcommand{\rvenue}[1]{\raisebox{-0.45ex}{\fontsize{6.8}{7.5}\selectfont\normalfont #1}}
\begin{table*}[t]
\centering
\caption{\textbf{Quantitative comparison on six restoration tasks.} All baselines are retrained with their official code and configurations, then evaluated under the same protocol. The best, second-best, and third-best results are highlighted in \textbf{\textcolor{rbestred}{red}}, \textbf{\textcolor{rsecondblue}{blue}}, and \textbf{\textcolor{rthirdgreen}{green}}, respectively. $^\dagger$ denotes real-captured degradations.}
\label{tab:r3_six_tasks}
\begingroup
\small
\setlength{\tabcolsep}{2.2pt}
\renewcommand{\arraystretch}{0.9}
\setlength{\aboverulesep}{0.25ex}\setlength{\belowrulesep}{0.35ex}
\begin{tabular*}{\textwidth}{@{}>{\raggedright\arraybackslash}p{3.02cm}@{\extracolsep{\fill}}*{8}{>{\centering\arraybackslash}p{1.54cm}}@{}}
\toprule
\multirow{2}{*}{\raisebox{-1ex}{\textbf{Method}}} & \multicolumn{8}{c}{\textit{Six-task Average}} \\
\cmidrule(lr){2-9}
 & PSNR$\uparrow$ & SSIM$\uparrow$ & LPIPS$\downarrow$ & DISTS$\downarrow$ & FID$\downarrow$ & MANIQA$\uparrow$ & \shortstack{CLIP-\\IQA+}$\uparrow$ & LIQE$\uparrow$ \\
\midrule\addlinespace[0.4ex]
PromptIR~\citep{Potlapalli2023PromptIR}\rvenue{NeurIPS'23} & 29.16 & .9095 & .0883 & .0746 & 22.06 & .3954 & .5759 & 3.388 \\
DiffUIR~\citep{Zheng2024DiffUIR}\rvenue{CVPR'24} & 28.72 & .9005 & .1075 & .0830 & 28.53 & .3920 & .5692 & 3.354 \\
AdaIR~\citep{Cui2025AdaIR}\rvenue{ICLR'25} & 29.46 & \rthird{.9110} & .0876 & .0741 & 22.09 & .3980 & .5787 & 3.428 \\
DFPIR~\citep{Tian2025DFPIR}\rvenue{CVPR'25} & 29.23 & .9079 & .0905 & .0765 & 22.39 & .3903 & .5805 & 3.403 \\
MoCE-IR~\citep{Zamfir2025MoCEIR}\rvenue{CVPR'25} & \rthird{29.49} & \rsecond{.9129} & \rthird{.0839} & \rthird{.0723} & \rthird{21.61} & \rsecond{.4047} & \rsecond{.5914} & \rsecond{3.497} \\
UDBM~\citep{Tu2026UDBM}\rvenue{ICML'26} & 28.98 & .9045 & .0926 & .0744 & 24.58 & .3905 & .5774 & 3.460 \\
R2R~\citep{Wang2026R2R}\rvenue{CVPR'26} & 29.21 & .9063 & .0905 & .0749 & 21.81 & .3896 & .5765 & 3.410 \\
MIRAGE~\citep{Ren2026MIRAGE}\rvenue{ICLR'26} & 29.47 & .9103 & .0890 & .0751 & 22.71 & \rthird{.4019} & \rthird{.5901} & \rthird{3.487} \\
\textbf{R\textsuperscript{3}-NAFNet (Ours)} & \rsecond{29.53} & .9086 & \rsecond{.0629} & \rsecond{.0613} & \rsecond{18.08} & .3960 & .5851 & 3.469 \\
\textbf{R\textsuperscript{3} (Ours)} & \rbest{30.34} & \rbest{.9198} & \rbest{.0535} & \rbest{.0563} & \rbest{17.04} & \rbest{.4214} & \rbest{.6036} & \rbest{3.605} \\
\bottomrule
\end{tabular*}
\rpanelgap
\begin{tabular*}{\textwidth}{@{}>{\raggedright\arraybackslash}p{3.02cm}@{\extracolsep{\fill}}*{9}{>{\centering\arraybackslash}p{1.40cm}}@{}}
\toprule
\multirow{2}{*}{\raisebox{-1ex}{\textbf{Method}}} & \multicolumn{3}{c}{\textit{Deraining (Test1200)}} & \multicolumn{3}{c}{\textit{Deblurring (GoPro)}} & \multicolumn{3}{c}{\textit{Low-light Enhancement (LOL-v2)$^\dagger$}} \\
\cmidrule(lr){2-4}\cmidrule(lr){5-7}\cmidrule(lr){8-10}
 & PSNR$\uparrow$ & SSIM$\uparrow$ & LPIPS$\downarrow$ & PSNR$\uparrow$ & SSIM$\uparrow$ & LPIPS$\downarrow$ & PSNR$\uparrow$ & SSIM$\uparrow$ & LPIPS$\downarrow$ \\
\midrule\addlinespace[0.4ex]
PromptIR~\citep{Potlapalli2023PromptIR}\rvenue{NeurIPS'23} & 31.63 & \rthird{.9018} & .0701 & 28.02 & .8600 & .1893 & 20.20 & .8518 & \rthird{.1457} \\
DiffUIR~\citep{Zheng2024DiffUIR}\rvenue{CVPR'24} & 31.36 & .8984 & .0732 & 27.77 & .8483 & .2105 & 19.12 & .8256 & .2090 \\
AdaIR~\citep{Cui2025AdaIR}\rvenue{ICLR'25} & \rbest{32.16} & \rbest{.9065} & \rthird{.0663} & 28.30 & .8651 & .1818 & 20.13 & .8469 & .1559 \\
DFPIR~\citep{Tian2025DFPIR}\rvenue{CVPR'25} & 31.53 & .8966 & .0750 & 27.89 & .8575 & .1933 & \rthird{21.00} & \rsecond{.8536} & .1469 \\
MoCE-IR~\citep{Zamfir2025MoCEIR}\rvenue{CVPR'25} & 30.37 & .8898 & .0758 & \rsecond{28.94} & \rsecond{.8777} & \rthird{.1651} & 19.79 & .8519 & .1494 \\
UDBM~\citep{Tu2026UDBM}\rvenue{ICML'26} & 31.04 & .8928 & .0758 & 28.75 & .8710 & .1745 & 19.13 & .8286 & .1844 \\
R2R~\citep{Wang2026R2R}\rvenue{CVPR'26} & 31.37 & .8954 & .0738 & 28.81 & .8690 & .1914 & 19.62 & .8347 & .1565 \\
MIRAGE~\citep{Ren2026MIRAGE}\rvenue{ICLR'26} & 31.55 & .8961 & .0718 & 28.10 & .8596 & .1924 & 20.11 & \rthird{.8529} & .1513 \\
\textbf{R\textsuperscript{3}-NAFNet (Ours)} & \rthird{31.75} & .9001 & \rsecond{.0614} & \rthird{28.87} & \rthird{.8732} & \rsecond{.1063} & \rbest{21.58} & .8465 & \rsecond{.1125} \\
\textbf{R\textsuperscript{3} (Ours)} & \rsecond{32.12} & \rsecond{.9052} & \rbest{.0560} & \rbest{30.15} & \rbest{.9013} & \rbest{.0801} & \rsecond{21.36} & \rbest{.8556} & \rbest{.1054} \\
\bottomrule
\end{tabular*}
\rpanelgap
\begin{tabular*}{\textwidth}{@{}>{\raggedright\arraybackslash}p{3.02cm}@{\extracolsep{\fill}}*{9}{>{\centering\arraybackslash}p{1.40cm}}@{}}
\toprule
\multirow{2}{*}{\raisebox{-1ex}{\textbf{Method}}} & \multicolumn{3}{c}{\textit{Raindrop Removal (RainDrop)$^\dagger$}} & \multicolumn{3}{c}{\textit{Dehazing (SOTS)}} & \multicolumn{3}{c}{\textit{Desnowing (Snow100K-S)}} \\
\cmidrule(lr){2-4}\cmidrule(lr){5-7}\cmidrule(lr){8-10}
 & PSNR$\uparrow$ & SSIM$\uparrow$ & LPIPS$\downarrow$ & PSNR$\uparrow$ & SSIM$\uparrow$ & LPIPS$\downarrow$ & PSNR$\uparrow$ & SSIM$\uparrow$ & LPIPS$\downarrow$ \\
\midrule\addlinespace[0.4ex]
PromptIR~\citep{Potlapalli2023PromptIR}\rvenue{NeurIPS'23} & 30.05 & .9138 & .0680 & 29.55 & .9762 & .0139 & 35.49 & .9536 & .0427 \\
DiffUIR~\citep{Zheng2024DiffUIR}\rvenue{CVPR'24} & 29.88 & .9138 & .0696 & \rthird{30.28} & .9732 & \rthird{.0131} & 33.92 & .9434 & .0698 \\
AdaIR~\citep{Cui2025AdaIR}\rvenue{ICLR'25} & 30.45 & .9158 & .0662 & 30.04 & \rthird{.9769} & \rthird{.0131} & 35.65 & .9550 & .0426 \\
DFPIR~\citep{Tian2025DFPIR}\rvenue{CVPR'25} & 30.12 & .9127 & .0704 & 29.42 & .9746 & .0149 & 35.42 & .9526 & .0428 \\
MoCE-IR~\citep{Zamfir2025MoCEIR}\rvenue{CVPR'25} & 30.54 & \rsecond{.9211} & .0649 & \rsecond{30.73} & \rbest{.9785} & \rsecond{.0124} & \rbest{36.55} & \rbest{.9585} & \rthird{.0358} \\
UDBM~\citep{Tu2026UDBM}\rvenue{ICML'26} & \rsecond{30.62} & .9161 & \rthird{.0620} & 29.38 & .9677 & .0146 & 34.96 & .9508 & .0446 \\
R2R~\citep{Wang2026R2R}\rvenue{CVPR'26} & 30.31 & .9160 & .0656 & 29.28 & .9684 & .0157 & 35.89 & .9541 & .0399 \\
MIRAGE~\citep{Ren2026MIRAGE}\rvenue{ICLR'26} & \rthird{30.61} & \rthird{.9198} & .0665 & 30.08 & .9766 & .0133 & \rsecond{36.33} & \rthird{.9570} & .0389 \\
\textbf{R\textsuperscript{3}-NAFNet (Ours)} & 30.45 & .9154 & \rsecond{.0449} & 29.62 & .9664 & .0177 & 34.92 & .9501 & \rsecond{.0344} \\
\textbf{R\textsuperscript{3} (Ours)} & \rbest{31.07} & \rbest{.9221} & \rbest{.0393} & \rbest{31.20} & \rsecond{.9772} & \rbest{.0112} & \rthird{36.15} & \rsecond{.9573} & \rbest{.0289} \\
\bottomrule
\end{tabular*}
\endgroup
\end{table*}

\textbf{\textit{Who-to-Borrow.}}
Less severely degraded units in the same image may preserve texture
that is obscured in a target unit. To restrict texture retrieval to
eligible references, we introduce \textit{Region-Gated Reference
Attention (RGRA)} and insert it midway through the Transformer block
sequence of each U-Net stage at the two lowest resolutions.
For a target unit $T$, the eligible reference set is
$\mathcal{R}_T = \{R \mid (R \to T) \in \mathbf{E}_\text{corr}\}$.
RGRA uses queries from $T$ and keys and values from $\mathcal{R}_T$,
all derived from the restoration network's features weighted by the
corresponding soft masks. For each reference unit $R$, we add
$\log(g_{RT} + \delta)$ to the attention logits associated with its
keys before softmax, where $g_{RT}$ is the structural gate weight and
$\delta$ is a small positive constant. The attention output passes
through a zero-initialized projection and updates only the target
unit. Units with an empty reference set bypass RGRA.

\subsection{Training Objective}
\label{sec:train}

We optimize R\textsuperscript{3} using a combination of reconstruction, region-balanced, and perceptual losses:
\begin{equation}
  \mathcal{L} = \mathcal{L}_{\text{rec}} + \lambda_r\,\mathcal{L}_{\text{reg}} + \lambda_p\,\mathcal{L}_{\text{per}},
  \label{eq:loss}
\end{equation}
where $\mathcal{L}_{\text{rec}}$ is the pixel-wise L1 reconstruction loss and $\mathcal{L}_{\text{per}}$ is the LPIPS loss~\citep{ZhangIESW18}. To prevent large regions from dominating optimization, we introduce a severity-weighted region-balanced loss:
\begin{equation}
  \mathcal{L}_{\text{reg}} = \frac{\sum_k (1+s_k)\, e_k}{\sum_k (1+s_k)},
  \label{eq:reg}
\end{equation}
where $e_k$ is the mean L1 error within region $k$, ensuring balanced contributions across regions while prioritizing severely degraded ones.

We further adopt progressive training. In the first stage, only \textit{Where-to-Start} is enabled to establish basic restoration capability. In the second stage, \textit{How-to-Transform} and \textit{Who-to-Borrow} are introduced with zero initialization, allowing the network to progressively exploit relational conditions while preserving the restoration capability acquired in the first stage. The complete training and inference procedures are provided in Algorithms S1 and S2 of the supplementary material.

%% file: sec/4_experiment.tex
\section{Experiments}
\label{sec:exp}

\subsection{Experimental Setup}

\textbf{Datasets and metrics.} In the six-task setting, we train and test on Rain13K~\citep{JiangWY0HL0J20} and Test1200~\citep{Zhang2018DIDMDN} for deraining, Snow100K and Snow100K-S~\citep{LiuJHH18} for desnowing, GoPro~\citep{Nah2017DeepDeblur} for motion deblurring, LOL-v2 Real~\citep{YangWHWL21} for low-light enhancement, RainDrop~\citep{QianTYS018} for raindrop removal, and RESIDE-OTS/SOTS-outdoor~\citep{LiRFTFZW19} for dehazing. PSNR and SSIM are computed on RGB channels, together with LPIPS~\citep{ZhangIESW18}and DISTS~\citep{DingMWS22} as full-reference metrics, FID~\citep{Heusel2017FID} as a distribution-level
metric, and MANIQA~\citep{Yang2022MANIQA}, CLIP-IQA+~\citep{Wang2023CLIPIQA}, and LIQE~\citep{Zhang2023LIQE} as no-reference metrics.

\textbf{Implementation details.} R\textsuperscript{3} is implemented in PyTorch on 8 NVIDIA A100 GPUs, with a Restormer~\citep{ZamirA0HK022} backbone trained from scratch. \textit{Where-to-Start} is first trained alone for 50k iterations, after which \textit{How-to-Transform} and \textit{Who-to-Borrow} are attached for another 250k iterations. We use AdamW with $(\beta_1, \beta_2) = (0.9, 0.999)$ and a weight decay of $10^{-4}$, an initial learning rate of $2\times10^{-4}$ with cosine decay, $384\times384$ patches, and a batch size of 56. We set $\kappa = 2.5$, $\eta = 0.2$, $\rho_{\min} = 0.5$, $\lambda_r = 1$, $\lambda_p = 0.05$, and an EMA decay of 0.995. Inference takes a single step on full-resolution images. Further implementation details are provided in the supplementary material.

\subsection{Main Results}

\begin{table}[t]
\centering
\caption{\textbf{Average results on CDD-11~\citep{Guo2024OneRestore}.} Results of the compared methods are taken from~\citep{Zhang2026ClearAIR}, and per-combination results are provided in the supplementary material. Colors follow Tab.~\ref{tab:r3_six_tasks}.}
\label{tab:r3_cdd11}
\begingroup
\small
\setlength{\tabcolsep}{3pt}
\renewcommand{\arraystretch}{1.0}
\begin{tabular*}{\columnwidth}{@{\hspace{0.45cm}}>{\raggedright\arraybackslash}p{3.6cm}@{\extracolsep{\fill}}cc@{\hspace{0.45cm}}}
\toprule
\textbf{Method} & PSNR$\uparrow$ & SSIM$\uparrow$ \\
\midrule
AirNet~\citep{Li2022AirNet}\rvenue{CVPR'22} & 23.75 & 0.814 \\
PromptIR~\citep{Potlapalli2023PromptIR}\rvenue{NeurIPS'23} & 25.90 & 0.850 \\
WeatherDiff~\citep{Ozdenizci2023WeatherDiff}\rvenue{TPAMI'23} & 22.49 & 0.799 \\
WGWSNet~\citep{Zhu2023WGWSNet}\rvenue{CVPR'23} & 26.96 & 0.863 \\
OneRestore~\citep{Guo2024OneRestore}\rvenue{ECCV'24} & 28.72 & \rthird{0.882} \\
AdaIR~\citep{Cui2025AdaIR}\rvenue{ICLR'25} & 28.40 & 0.873 \\
MoCE-IR~\citep{Zamfir2025MoCEIR}\rvenue{CVPR'25} & \rthird{29.05} & 0.881 \\
ClearAIR~\citep{Zhang2026ClearAIR}\rvenue{AAAI'26} & \rsecond{29.34} & \rsecond{0.886} \\
\textbf{R\textsuperscript{3} (Ours)} & \rbest{30.29} & \rbest{0.887} \\
\bottomrule
\end{tabular*}
\endgroup
\end{table}

\subsubsection{Setting 1: Six Degradation Tasks.}
We conduct experiments under the six-degradation setting, covering deraining, deblurring, low-light enhancement, raindrop removal, dehazing, and desnowing.
As shown in \cref{tab:r3_six_tasks}, R\textsuperscript{3} achieves the best results on all averaged metrics, which surpasses the best competing baseline MoCE-IR~\cite{Zamfir2025MoCEIR} by 0.85~dB and reduces LPIPS by about 36\%.
As shown in \cref{fig:qual_six}, R\textsuperscript{3} recovers sharp object boundaries in deblurring, produces tones closest to the ground truth in low-light enhancement, and best preserves the textures on the peaches and wooden boards in desnowing.
We attribute these improvements to the region-wise design of the three interfaces: \textit{Where-to-Start} grants severely degraded regions more generative freedom, \textit{How-to-Transform} adapts each region's transformation to its semantics and degradation, and \textit{Who-to-Borrow} retrieves texture from clearer counterparts in the image.

\begin{figure}[t]
  \centering
  \includegraphics[width=\linewidth]{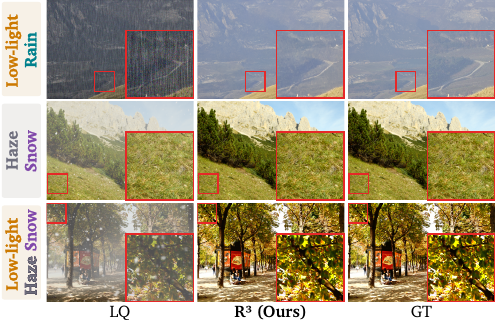}
  \caption{\textbf{Qualitative results on CDD-11.} Zoom in for details.}
  \label{fig:qual_cdd}
\end{figure}

\begin{table}[t]
\centering
\caption{\textbf{Perceptual quality under the three-task and five-task settings.} Results are averaged over five test sets per setting. Colors follow Tab.~\ref{tab:r3_six_tasks}.}
\label{tab:three_five_task}
\begingroup
\footnotesize
\setlength{\tabcolsep}{2pt}
\setlength{\rhighlightwidth}{0.9cm}
\begin{tabular*}{\columnwidth}{@{}c@{\hspace{3pt}}l@{\extracolsep{\fill}}ccccc@{}}
\toprule
 & Method & LPIPS$\downarrow$ & DISTS$\downarrow$ & FID$\downarrow$ & MANIQA$\uparrow$ & LIQE$\uparrow$ \\
\midrule
\multirow{6}{*}[-1.3pt]{\rotatebox{90}{\textit{Three-task}}}
 & AdaIR~\citep{Cui2025AdaIR}\rvenue{ICLR'25} & .0803 & .0817 & 32.87 & \rsecond{.4642} & 4.207 \\
 & DFPIR~\citep{Tian2025DFPIR}\rvenue{CVPR'25} & \rsecond{.0737} & .0752 & 29.88 & .4626 & \rthird{4.213} \\
 & MoCE-IR~\citep{Zamfir2025MoCEIR}\rvenue{CVPR'25} & \rsecond{.0737} & \rsecond{.0731} & \rsecond{27.78} & .4602 & 4.195 \\
 & MIRAGE~\citep{Ren2026MIRAGE}\rvenue{ICLR'26} & .0793 & .0777 & 31.16 & .4627 & \rsecond{4.220} \\
 & R2R~\citep{Wang2026R2R}\rvenue{CVPR'26} & \rthird{.0743} & \rthird{.0734} & \rthird{28.05} & \rthird{.4634} & 4.198 \\
 & \textbf{R\textsuperscript{3} (Ours)} & \rbest{.0491} & \rbest{.0628} & \rbest{20.68} & \rbest{.4671} & \rbest{4.298} \\
\midrule
\multirow{6}{*}[-1.3pt]{\rotatebox{90}{\textit{Five-task}}}
 & AdaIR~\citep{Cui2025AdaIR}\rvenue{ICLR'25} & .0894 & .0764 & 30.36 & .4056 & 3.501 \\
 & DFPIR~\citep{Tian2025DFPIR}\rvenue{CVPR'25} & .0796 & .0715 & 28.36 & .4023 & 3.466 \\
 & MoCE-IR~\citep{Zamfir2025MoCEIR}\rvenue{CVPR'25} & \rthird{.0781} & \rthird{.0696} & \rthird{27.53} & .4196 & 3.646 \\
 & MIRAGE~\citep{Ren2026MIRAGE}\rvenue{ICLR'26} & .0858 & .0731 & 28.86 & \rthird{.4208} & \rthird{3.648} \\
 & R2R~\citep{Wang2026R2R}\rvenue{CVPR'26} & \rsecond{.0737} & \rsecond{.0685} & \rsecond{25.28} & \rsecond{.4249} & \rsecond{3.663} \\
 & \textbf{R\textsuperscript{3} (Ours)} & \rbest{.0535} & \rbest{.0562} & \rbest{20.89} & \rbest{.4317} & \rbest{3.704} \\
\bottomrule
\end{tabular*}
\endgroup
\end{table}

\subsubsection{Setting 2: Composite Degradation Task.}
Real-world images are often affected by multiple co-occurring degradations.
We therefore evaluate R\textsuperscript{3} on the composite-degradation benchmark CDD-11~\cite{Guo2024OneRestore}.
As shown in \cref{tab:r3_cdd11}, R\textsuperscript{3} achieves the best PSNR and SSIM, surpassing the second-best ClearAIR~\cite{Zhang2026ClearAIR} by 0.95~dB in PSNR.
\cref{fig:qual_cdd} further shows that R\textsuperscript{3} removes rain streaks while recovering the terrain structure under low light, restores natural colors and grass textures under haze and snow, and recovers brightness and foliage details even under the triple degradation.
We attribute this to the region-wise degradation categories and relative severity levels that the \textit{MLLM-based RRP} provides to the relation graph, which allow each region to be restored according to its own degradation. Per-combination quantitative results are provided in Supplementary Table~S4.

\begin{figure}[t]
\centering
\includegraphics[width=\linewidth]{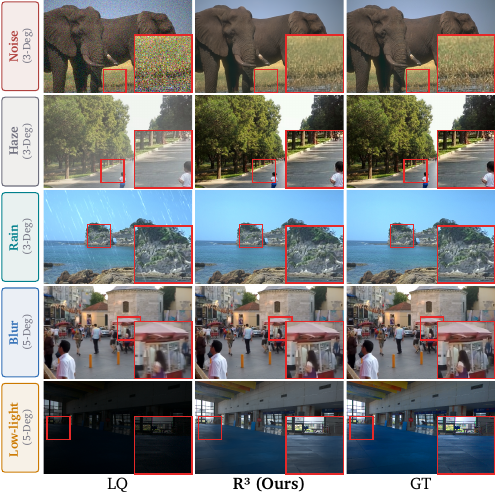}
\caption{\textbf{Qualitative results of R\textsuperscript{3} on individual degradations.} Red boxes mark the zoomed-in regions. Zoom in for details.}
\label{fig:qual_deg}
\end{figure}

\begin{table}[t]
\centering
\caption{\textbf{Ablation on relation interfaces.} Average results over six tasks.}
\label{tab:ablation}
\small
\setlength{\tabcolsep}{6pt}
\begin{tabular}{cccccc}
\toprule
Index & WTS & HTT & WTB & PSNR$\uparrow$ & SSIM$\uparrow$ \\
\midrule
(a) & \ding{51} & \ding{55} & \ding{55} & 29.88 & 0.914 \\
(b) & \ding{55} & \ding{51} & \ding{55} & 30.04 & 0.916 \\
(c) & \ding{55} & \ding{55} & \ding{51} & 29.70 & 0.912 \\
\midrule
(d) & \ding{51} & \ding{51} & \ding{55} & 30.16 & 0.917 \\
(e) & \ding{55} & \ding{51} & \ding{51} & 30.10 & 0.917 \\
(f) & \ding{51} & \ding{55} & \ding{51} & 29.96 & 0.915 \\
\midrule
Ours & \ding{51} & \ding{51} & \ding{51} & \textbf{30.34} & \textbf{0.920} \\
\bottomrule
\end{tabular}
\end{table}

\subsubsection{Setting 3: Additional All-in-One Protocols.}
Following~\cite{Li2022AirNet,Potlapalli2023PromptIR,ZhangHYYYZZ23}, we further evaluate R\textsuperscript{3} under the three-task and five-task all-in-one settings.
As shown in \cref{tab:three_five_task}, although these synthetic degradations exhibit weaker spatial heterogeneity, R\textsuperscript{3} still achieves superior performance, reaching best results in five perceptual metrics.
This indicates that region-level relational modeling remains effective when degradations are nearly uniform.
The qualitative results in \cref{fig:qual_deg} further verify the effectiveness of R\textsuperscript{3} on synthetic degradations.

\subsection{Ablation Study}
\label{sec:ablation}

All ablation variants follow the same training settings as the main experiments, and we report the average results over the six tasks.

\textbf{Relation interfaces.}
As shown in Tab.~\ref{tab:ablation}, we ablate all combinations of
\textit{Where-to-Start} (WTS), \textit{How-to-Transform} (HTT),
and \textit{Who-to-Borrow} (WTB). Single-interface and pairwise
variants yield lower performance than the full model, which achieves
the best results (30.34~dB PSNR and 0.920 SSIM), demonstrating
the complementary effects of the three interfaces.

\begin{table}[t]
\centering
\caption{\textbf{Ablation on the relational condition.} $^\dagger$: the condition of the trained R\textsuperscript{3} is corrupted at test time; others are retrained without the component.}
\label{tab:ablation_graph}
\small
\setlength{\tabcolsep}{10pt}
\begin{tabular}{@{\hspace{12pt}}lcc@{\hspace{12pt}}}
\toprule
Variant & PSNR$\uparrow$ & SSIM$\uparrow$ \\
\midrule
w/o TCV & 30.05 & 0.917 \\
w/o semantic embed. & 29.98 & 0.915 \\
\midrule
Semantics zeroed$^\dagger$ & 29.67 & 0.914 \\
Shuffled across regions$^\dagger$ & 29.79 & 0.917 \\
\midrule
\textbf{R\textsuperscript{3} (Full)} & \textbf{30.34} & \textbf{0.920} \\
\bottomrule
\end{tabular}
\end{table}

\textbf{Graph construction.}
As shown in Tab.~\ref{tab:ablation_graph}, removing TCV or semantic
embeddings during training leads to performance degradation.
Furthermore, zeroing or shuffling semantic embeddings at test
time causes more pronounced drops. These results demonstrate the
importance of reliable correspondence verification and region-specific
semantic conditioning for effective region-relation reasoning.

\begin{table}[t]
\centering
\caption{\textbf{Efficiency comparison.} Params are in millions and latency is in milliseconds, both measured on a $512\times512$ input on a single NVIDIA A100 GPU.}
\label{tab:efficiency}
\small
\setlength{\tabcolsep}{2pt}
\begin{tabular*}{\columnwidth}{@{}l@{\extracolsep{\fill}}cccc@{}}
\toprule
Method & TMACs & NFE & Latency & Params \\
\midrule
PromptIR~\citep{Potlapalli2023PromptIR} & 0.69 & -- & 138.4 & 36M \\
AdaIR~\citep{Cui2025AdaIR} & 0.65 & -- & 148.6 & 29M \\
DFPIR~\citep{Tian2025DFPIR} & 0.66 & -- & 141.8 & 31M \\
MoCE-IR~\citep{Zamfir2025MoCEIR} & 0.38 & -- & 115.5 & 25M \\
\midrule
WeatherDiff~\citep{Ozdenizci2023WeatherDiff} & 629.77 & 25 & 24034.5 & 83M \\
DA-CLIP~\citep{Luo2024DACLIP} & 56.46 & 100 & 4721.3 & 232M \\
DiffUIR~\citep{Zheng2024DiffUIR} & 1.44 & 3 & 214.5 & 36M \\
UDBM~\citep{Tu2026UDBM} & 0.19 & 1 & 44.6 & 56M \\
\midrule
\textbf{R\textsuperscript{3}} & \textbf{0.73} & \textbf{1} & \textbf{170.9} & \textbf{41M} \\
\textbf{R\textsuperscript{3}-NAFNet} & \textbf{0.08} & \textbf{1} & \textbf{47.1} & \textbf{33M} \\
\bottomrule
\end{tabular*}
\end{table}

\textbf{Compute efficiency.}
As shown in Tab.~\ref{tab:r3_six_tasks} and~\ref{tab:efficiency}, R\textsuperscript{3} restores in a single step (NFE\,=\,1), halving the computation of the multi-step DiffUIR while reducing its LPIPS by 50\%.
With a NAFNet~\citep{chen2022simple} backbone, R\textsuperscript{3}-NAFNet needs only 83.1 GMACs, the fewest among all compared methods. This demonstrates that
the proposed region-relation framework
remains effective with a lightweight backbone.

%% file: sec/5_Conclusion.tex
\section{Conclusion}

We introduce R\textsuperscript{3}, a region-relation reasoning framework for AiOIR that models spatially heterogeneous restoration as intra-image evidence routing through severity-order and content-correspondence relations. By explicitly exploiting inter-region relations, R\textsuperscript{3} enables coordinated region-wise restoration through a graph-guided single-step diffusion bridge. It achieves state-of-the-art performance across six restoration tasks and strong results on composite-degradation benchmarks, demonstrating its effectiveness in handling heterogeneous degradations.